\documentclass[letterpaper]{article} 
\usepackage[preprint]{aaai2027}  
\usepackage[hyphens]{url}  
\usepackage{graphicx} 
\usepackage{natbib}  
\usepackage{caption} 
\usepackage{amsmath}
\usepackage{amssymb}
\usepackage{booktabs}
\usepackage{multirow}
\usepackage{tabularx}
\usepackage{algorithm}
\usepackage{algpseudocode}
\algrenewcommand\algorithmicrequire{\textbf{Input:}}
\algrenewcommand\algorithmicensure{\textbf{Output:}}
\newcommand{\cmark}{\ensuremath{\checkmark}}
\newcommand{\xmark}{\ensuremath{\times}}
\newcommand{\methodvenue}[3]{#1\textsuperscript{\ensuremath{#2}}\nobreak\hspace{0.12em}\raisebox{-0.2ex}{\rmfamily #3}}

\title{Verify-Before-Fuse: Cross-Modal Compatibility Verification and Adaptive Fusion for In-the-Wild Multimodal Depression Detection}
\author{
    Fangyuan Liu\textsuperscript{\rm 1},
    Sirui Zhao\textsuperscript{\rm 1,*},
    Guo Cheng\textsuperscript{\rm 1},
    Xiaohao Wang\textsuperscript{\rm 1},
    Wenling Wu\textsuperscript{\rm 1},
    Yangsong Zhang\textsuperscript{\rm 2},
    Enhong Chen\textsuperscript{\rm 1,*}
}
\affiliations{
    \textsuperscript{\rm 1}State Key Laboratory of Cognitive Intelligence, University of Science and Technology of China, Hefei, China\\
    \textsuperscript{\rm 2}School of Computer Science and Technology, Southwest University of Science and Technology, Mianyang, China\\
    \textsuperscript{\rm *}Corresponding authors. liufangyuan@mail.ustc.edu.cn, \{siruit, cheneh\}@ustc.edu.cn
}

\begin{document}

\maketitle

\begin{abstract}
In-the-wild multimodal depression detection from vlogs is challenged by unreliable and incompatible evidence across modalities. Existing fusion methods typically follow a Fusion-First paradigm, implicitly assuming that available modalities are suitable for direct fusion, which can amplify noisy signals or conflicting cues. Motivated by the multisensory inference mechanism in cognitive neuroscience, which suggests that the brain assesses individual sensory reliability and cross-modal consistency before integration, we propose VeriFuse, a Verify-Before-Fuse framework that evaluates whether cross-modal evidence supports integration before fusion. VeriFuse models modality-specific distributions via Gaussian Evidence Estimation and assesses their consistency through Cross-Modal Compatibility Verification. Based on the verified evidence relation, Adaptive Fusion softly routes between a consensus candidate and a reliability-weighted fallback candidate. Finally, Fusion-State-Aware Prediction leverages the verified fusion state to detect depression. Extensive experiments on D-Vlog and LMVD demonstrate that VeriFuse consistently outperforms state-of-the-art methods, with comprehensive analyses validating the effectiveness and robustness of the proposed Verify-Before-Fuse framework.
\end{abstract}

\section{Introduction}

Depression is a prevalent mental disorder affecting hundreds of millions of
people worldwide and substantially impairing quality of life
\cite{who2025depression}. Beyond self-reported symptoms, depression is
associated with observable behavioral changes in facial expressions, body
movements, and vocal patterns \cite{alghowinem2018multimodal}, providing
valuable cues for automatic depression detection. Emerging studies have increasingly shifted towards in-the-wild scenarios, analyzing spontaneous behaviors from unconstrained vlog videos. Compared with controlled
recordings, social-media vlogs introduce substantial variations in acoustic and
visual conditions, making robust multimodal modeling particularly challenging.

Recent advances have developed increasingly sophisticated multimodal fusion
architectures for in-the-wild depression detection. Early approaches leverage
cross-modal attention to facilitate information exchange between audio and
visual streams \cite{yoon2022dvlog}. Subsequent methods further capture
temporal and spatio-temporal dependencies through interaction networks and
Transformer-based architectures, such as TAMFN, DepMSTAT, and DepFormer
\cite{zhou2023tamfn,tao2024depmstat,liu2025depformer}. More recently,
state-space models have been introduced to model long-range multimodal
dependencies through progressive interaction mechanisms
\cite{ye2025depmamba,11465117}. Despite their effectiveness, these approaches
share a common Fusion-First assumption: multimodal evidence is
implicitly considered suitable for joint aggregation once extracted.

\begin{figure}[t]
    \centering
    \includegraphics[width=\columnwidth]{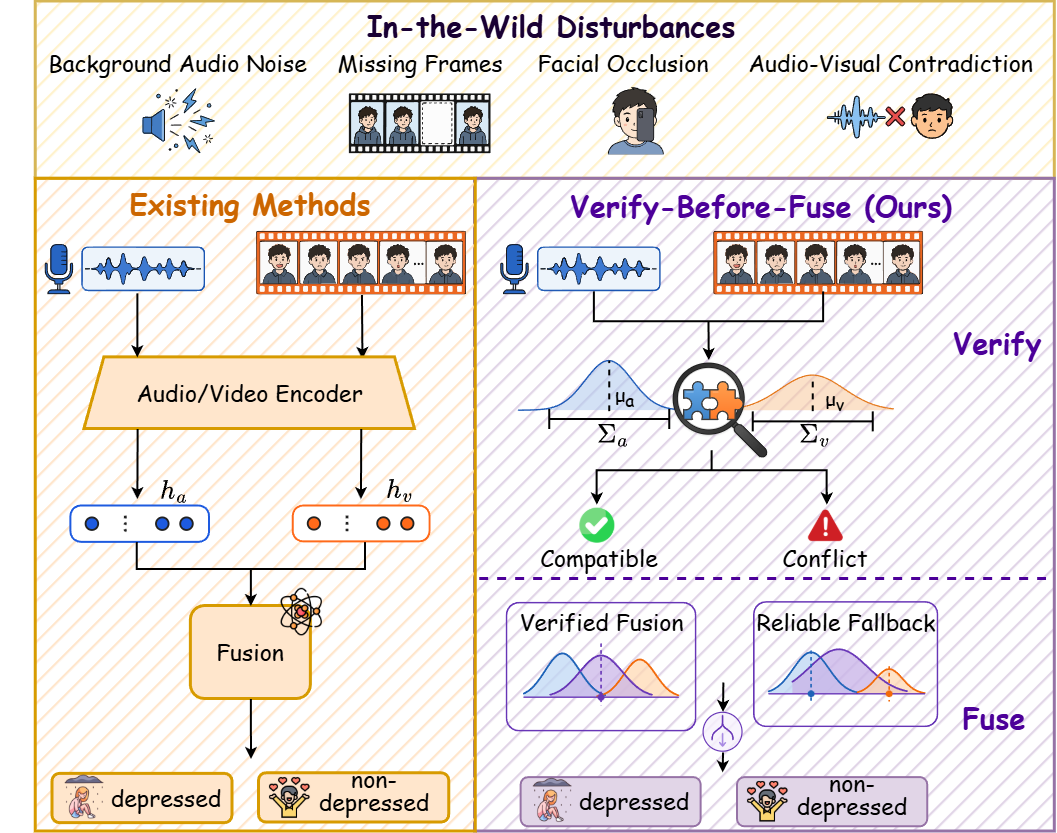}
    \caption{Existing methods fuse indiscriminately; VeriFuse verifies evidence reliability and compatibility before fusion.}
    \label{fig:motivation}
\end{figure}

As illustrated in Figure~\ref{fig:motivation}, this assumption can be violated
in in-the-wild depression detection scenarios due to two fundamental challenges.
First, individual modalities can become unreliable due to environmental
disturbances, such as background noise, facial occlusion, illumination changes,
or missing frames. In such cases, the corresponding modality may provide
degraded or misleading evidence. Second, depression-related behaviors may
exhibit cross-modal incongruence, where different behavioral channels convey
inconsistent affective cues \cite{alghowinem2018multimodal}. For example,
altered psychomotor behavior or expressive masking may lead to facial
expressions and vocal prosody that do not fully align with each other. However, under the Fusion-First assumption, indiscriminate fusion of such unreliable or incompatible evidence may amplify noisy signals or introduce conflicting information, thereby weakening the discriminative cues from more reliable modalities.

Cognitive neuroscience has shown that human perception relies on multisensory
inference rather than blind integration to process information from different
modalities \cite{ernst2002humans,stein1993merging}. Instead of blindly
combining sensory inputs, the brain evaluates individual sensory reliability and cross-modal consistency to
determine whether cues should be integrated: compatible signals are combined
and weighted according to their reliability to form a robust percept, whereas
conflicting cues are treated as separate sources. This  multisensory inference mechanism
suggests that multimodal learning models should not merely capture feature
interactions, but also evaluate whether available evidence supports integration
before fusion.

Inspired by this multisensory inference mechanism, we propose \textbf{VeriFuse}, a
Verify-Before-Fuse framework for in-the-wild multimodal depression detection that verifies whether cross-modal evidence supports integration before fusion.
VeriFuse first extracts modality-specific temporal evidence via a Temporal
Evidence Encoder, then verifies whether the multimodal evidence supports integration:
Gaussian Evidence Estimation models each modality's evidence as a distribution to estimate its reliability, while Cross-Modal Compatibility Verification evaluates cross-modal consistency. Conditioned on this verified relation, Adaptive Fusion softly routes between the reliability-weighted consensus and fallback. Finally, Fusion-State-Aware Prediction uses the verified fusion state for the final depression prediction.

Our main contributions are summarized as follows:
\begin{itemize}
    \item We propose \textbf{VeriFuse}, a Verify-Before-Fuse framework inspired by the
multisensory inference mechanism, which verifies whether cross-modal evidence
supports integration before fusion.
    \item We introduce Gaussian Evidence Estimation, which models evidence distributions to estimate reliability, and Cross-Modal Compatibility Verification, which evaluates the compatibility between modalities.

    \item We develop Adaptive Fusion and Fusion-State-Aware Prediction mechanisms that softly route between reliability-weighted consensus and fallback candidate based on the verified evidence relation.
    
    \item Extensive experiments on D-Vlog and LMVD demonstrate consistent improvements over state-of-the-art methods, with comprehensive analyses validating the effectiveness and robustness of the proposed Verify-Before-Fuse framework.
\end{itemize}
\section{Related Work}
\subsection{In-the-wild Multimodal Depression Detection}
Early depression detection relied on constrained clinical datasets \cite{gratch2014distress,valstar2016avec,ringeval2019avec}, whereas recent benchmarks move to naturalistic recordings such as D-Vlog \cite{yoon2022dvlog} and LMVD \cite{he2026lmvd}, introducing occlusion, pose variation, and tracking failures. Gimeno et al. \cite{gimeno2024videodepression} address this with a multimodal temporal model distilling non-verbal cues (face, audio, body, gaze) from noisy user-generated videos, showing these are essential for in-the-wild detection. Subsequent work builds expressive audio-visual encoders fusing the two streams via cross-attention \cite{zhou2023tamfn,ye2025depformer,liu2025depformer}, spatio-temporal transformers \cite{tao2024depmstat}, or state-space models \cite{ye2025depmamba,11465117}. Yet these methods fuse through learned weights, taking cross-modal agreement for granted, leaving compatibility implicit. VeriFuse instead treats audio-visual compatibility as an explicit, verifiable variable governing fusion.

\subsection{Adaptive Multimodal Fusion}
Existing multimodal fusion spans static tensor \cite{zadeh2017tfn,liu2018lowrank} and attention-based \cite{tsai2019mult,hazarika2020misa,rahman2020magbert} architectures, alongside reliability-aware designs such as uncertainty estimation \cite{gao2024eau,sensoy2018evidential,han2023dynamic}, dynamic routing \cite{han2024fusemoe,arevalo2017gmu}, and modality dropout \cite{gu2025moddrop,neverova2016moddrop}. Recent advances further tackle cross-modal conflict at the representation level (e.g., CACR \cite{wang2026cacr}, DCAF \cite{lv2026dcaf}). However, these approaches do not formulate fusion as an explicit choice between a verified cross-modal consensus and a reliability-weighted fallback under conflict. VeriFuse instead evaluates compatibility before integration and routes between these two candidates based on the verified evidence relation.

\begin{figure*}[t]
    \centering
    \includegraphics[width=1\textwidth]{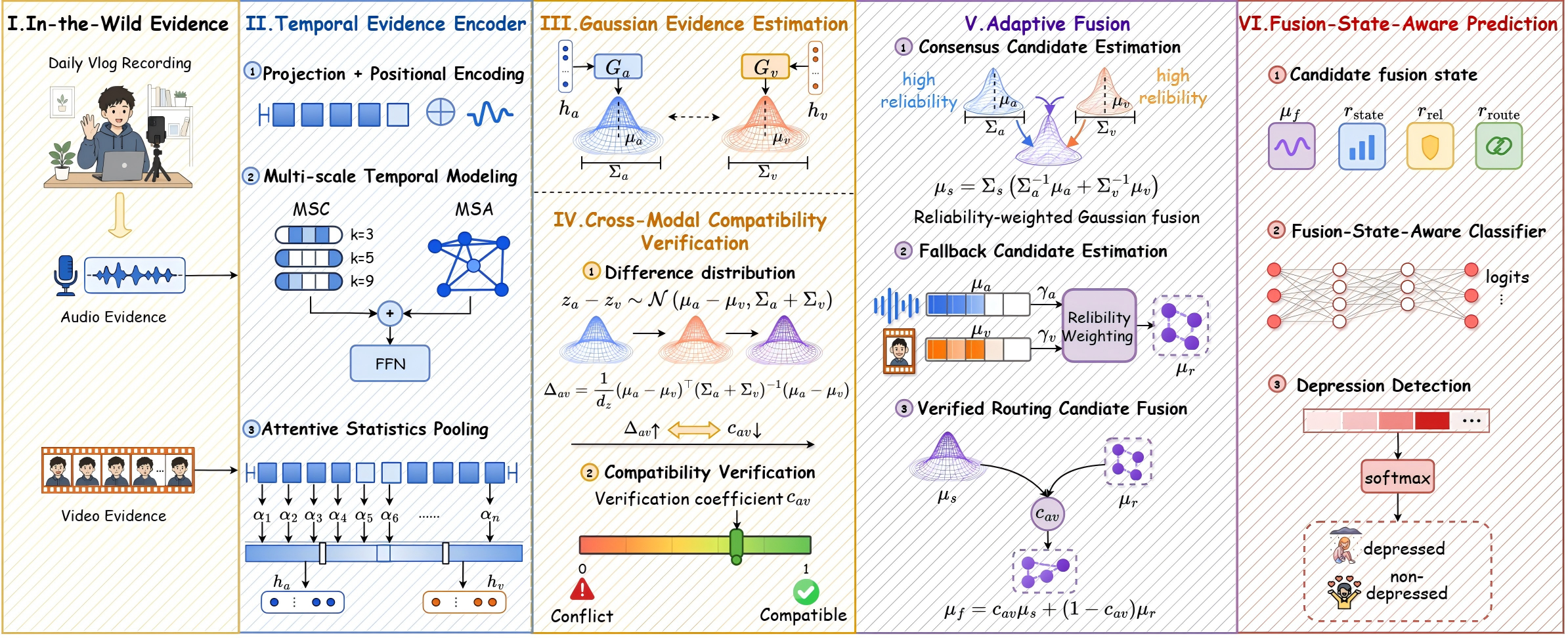}
    \caption{The overall architecture of our proposed model VeriFuse.}
    \label{fig:framework}
\end{figure*}
\section{Methodology}

As illustrated in Figure~\ref{fig:framework}, the proposed VeriFuse framework initially employs a Temporal Evidence Encoder to extract modality-specific temporal representations from audio and visual sequences. To robustly integrate these representations, we introduce a Verify-Before-Fuse mechanism, implemented through four distinct functional modules: Gaussian Evidence Estimation (GE), Cross-Modal Compatibility Verification (CMCV), Adaptive Fusion (AF), and Fusion-State-Aware Prediction (FSAP). Detailed descriptions of each component are provided in the following subsections.

\subsection{Temporal Evidence Encoder}
Depression-related behavioral cues are temporally sparse and vary substantially across individuals. Short-lived events, such as transient facial movements or vocal changes, provide local evidence, whereas longer-term behavioral variation provides complementary context. We therefore use a temporal evidence encoder to capture local patterns and long-range dependencies in each modality.

Formally, let $X_m=\{x_m^t\}_{t=1}^{T_m}$ denote the input sequence of modality
$m\in\{a,v\}$, where $a$ and $v$ index the audio and visual streams,
$T_m$ is the sequence length, and each frame
$x_m^t\in\mathbb{R}^{d_m}$ with $d_m$ the modality-specific feature
dimension. We project each modality into a shared $d_z$-dimensional latent space
with temporal positional encoding, yielding $H_m^0\in\mathbb{R}^{T_m\times d_z}$:
\begin{equation}
H_m^0=\operatorname{Proj}_m(X_m)+P_m,
\label{eq:temporal-input}
\end{equation}
where $\operatorname{Proj}_m(\cdot)$ denotes a modality-specific linear
projection and $P_m$ represents sinusoidal positional encoding.

To handle variable-length inputs, we introduce a binary validity mask
$M_m\in\{0,1\}^{T_m}$, which indicates valid temporal positions and is propagated
through all temporal evidence blocks to prevent invalid steps from contributing
to temporal aggregation. Starting from $H_m^0$, $L$ temporal blocks progressively
refine the modality-specific evidence representation:
\begin{equation}
\begin{aligned}
\tilde{H}_m^\ell &= \operatorname{MSC}(H_m^{\ell-1}, M_m) + \operatorname{MSA}(H_m^{\ell-1}, M_m), \\
H_m^\ell &= \operatorname{FFN}(\tilde{H}_m^\ell, M_m), \qquad \ell=1,\ldots,L
\end{aligned}
\label{eq:temporal-block}
\end{equation}
where $\operatorname{MSC}$ (Multi-Scale Convolution) captures local temporal dynamics through multi-scale
convolutions, while $\operatorname{MSA}$ (Multi-Head Self-Attention) captures long-range dependencies via
masked self-attention. The $\operatorname{FFN}$ further transforms the aggregated
temporal evidence representation.

After $L$ blocks, the encoder outputs the modality-specific sequence
$H_m^L=\{h_m^t\}_{t=1}^{T_m}$, where $h_m^t\in\mathbb{R}^{d_z}$.
We apply attentive statistics pooling (ASP) to obtain a fixed-dimensional
representation $h_m\in\mathbb{R}^{d_z}$. Specifically, ASP computes attention weights
$\{\alpha_m^t\}_{t=1}^{T_m}$ over valid positions indicated by $M_m$, and
aggregates the sequence statistics as:
\begin{equation}
\begin{aligned}
\bar{h}_m &= \sum_{t=1}^{T_m} \alpha_m^t h_m^t, \qquad
s_m = \sqrt{\sum_{t=1}^{T_m} \alpha_m^t (h_m^t-\bar{h}_m)^2}, \\
h_m &= \operatorname{Proj}_{\mathrm{ASP}} ( [\bar{h}_m \parallel s_m] ).
\end{aligned}
\label{eq:asp-pooling}
\end{equation}

The temporal representation $h_m$ retains both the central tendency and temporal variation of the encoded sequence.

\subsection{Gaussian Evidence Estimation}
To estimate modality-specific evidence reliability, we model each modality as a
Gaussian distribution in the latent space. Specifically, a modality-specific
network $G_m$ maps the temporal representation $h_m$ to a latent mean
$\mu_m\in\mathbb{R}^{d_z}$ and a diagonal covariance
$\Sigma_m\in\mathbb{R}^{d_z\times d_z}$:
\begin{equation}
\begin{aligned}
(\mu_m, \Sigma_m) &= G_m(h_m),
\end{aligned}
\label{eq:gaussian-estimation}
\end{equation}
where $G_m$ is a Gaussian evidence head: a lightweight network that takes
$h_m\in\mathbb{R}^{d_z}$ and outputs the mean $\mu_m$ together with
per-dimension log-variances $\log\sigma_m^2$, so that the covariance is the
diagonal matrix $\Sigma_m=\operatorname{diag}(\exp(\log\sigma_m^2))$.

The estimated covariance $\Sigma_m$ provides reliability cues through latent
dispersion, which enables subsequent compatibility verification and adaptive
fusion.

\subsection{Cross-Modal Compatibility Verification}
Before adaptive fusion, VeriFuse evaluates the compatibility between the audio
and visual Gaussian evidence estimates. Let $z_a\sim\mathcal{N}(\mu_a,\Sigma_a)$ and
$z_v\sim\mathcal{N}(\mu_v,\Sigma_v)$ denote the independent modality-specific Gaussian evidence variables. Their latent difference is distributed as:
\begin{equation}
z_a-z_v \sim \mathcal{N}
\left(\mu_a-\mu_v,\Sigma_a+\Sigma_v\right).
\label{eq:difference-distribution}
\end{equation}

Based on this difference distribution, we measure cross-modal discrepancy using a scaled squared Mahalanobis distance:
\begin{equation}
\Delta_{av}= \frac{1}{d_z} (\mu_a-\mu_v)^\top (\Sigma_a+\Sigma_v)^{-1} (\mu_a-\mu_v).
\label{eq:normalized-disagreement}
\end{equation}

A larger $\Delta_{av}$ indicates stronger discrepancy between the two
modalities relative to their estimated dispersion, while a smaller value
suggests more compatible evidence. We map $\Delta_{av}$ to a continuous verification coefficient $c_{av}$ that
controls subsequent adaptive fusion:
\begin{equation}
c_{av}=g_{\min}+(1-g_{\min})
\sigma\left(b_c-\lambda_c\log(1+\Delta_{av})/\tau_c\right),
\label{eq:verification-coefficient}
\end{equation}
where $\sigma(\cdot)$ is the sigmoid function, $b_c$ is a learnable center,
$\lambda_c$ is a fixed scale hyperparameter, $\tau_c$ is the fixed compatibility
temperature, and $g_{\min}$ is a fixed lower bound that preserves a residual
contribution from the consensus estimate. Smaller $c_{av}$ indicates lower compatibility and shifts fusion toward the fallback estimate.

\subsection{Adaptive Fusion}
Adaptive Fusion constructs two complementary fusion candidates and combines
them according to the verification coefficient $c_{av}$. The first candidate is a
reliability-weighted consensus estimate obtained through a Product-of-Experts (PoE).
Under the Gaussian evidence assumption, combining the two modality evidence
distributions yields $\mathcal{N}(\mu_s,\Sigma_s)$:
\begin{equation}
\begin{aligned}
\Sigma_s &= \left(\Sigma_a^{-1}+\Sigma_v^{-1}\right)^{-1},\\
\mu_s &= \Sigma_s
\left(\Sigma_a^{-1}\mu_a+\Sigma_v^{-1}\mu_v\right).
\end{aligned}
\label{eq:fused-params}
\end{equation}

When both modality distributions are concentrated yet conflicting, the consensus estimate $\mu_s$ is not well supported by either source. Therefore, to provide an alternative under cross-modal conflict, we introduce a
reliability-weighted fallback estimate $\mu_r$. Instead of enforcing agreement
between modalities, the fallback adaptively emphasizes the more reliable
modality while preserving a soft combination of both evidence estimates. For
the diagonal variance vector $v_m=\operatorname{diag}(\Sigma_m)$, we combine a
dispersion score and an inverse-variance score:
\begin{equation}
\begin{aligned}
\mu_r &= \gamma_a\mu_a+\gamma_v\mu_v,\\
u_m &= \log\!\left(1+\frac{1}{d_z}\sum_j v_{m,j}\right),\\
p_m &= \log\!\left(1+\frac{1}{d_z}\sum_j v_{m,j}^{-1}\right),\\
[\gamma_a,\gamma_v]
&=
\operatorname{softmax}
\left(
[p_a-\rho u_a,\ p_v-\rho u_v]/\tau_f
\right).
\end{aligned}
\label{eq:fallback}
\end{equation}

Here $u_m$ measures evidence dispersion and $p_m$ its concentration. In the
weighting logit $p_m-\rho u_m$, the scalar $\rho\ge 0$ trades off the
dispersion penalty against the concentration reward, favoring modalities that
are both concentrated and low-dispersion; $\tau_f$ is a softmax temperature.
The resulting weights thus emphasize the more reliable modality while
retaining a soft combination of both. Finally, the verification coefficient
$c_{av}$ adaptively combines the two candidates:
\begin{equation}
\mu_f=c_{av}\mu_s+(1-c_{av})\mu_r.
\label{eq:adaptive-fusion}
\end{equation}

When cross-modal evidence is compatible, a larger $c_{av}$ emphasizes the
consensus estimate. As variance-normalized disagreement increases, $c_{av}$
decreases and shifts the fusion toward the reliability-weighted fallback. The
lower bound $g_{\min}$ preserves a residual contribution from the consensus
estimate for stable optimization.
\subsection{Fusion-State-Aware Prediction}
While the adaptively fused representation $\mu_f$ encapsulates the final evidence, it inherently abstracts away the underlying fusion dynamics. To retain this critical context, the predictor $C_f$ is conditioned on both $\mu_f$ and compact descriptors of the fusion state:
\begin{equation}
    \hat{y} = C_f \left( \left[ \mu_f \parallel r_{\mathrm{state}} \parallel r_{\mathrm{rel}} \parallel r_{\mathrm{route}} \right] \right)
    \label{eq:relation-aware-readout}
\end{equation}
where $r_{\mathrm{state}}=[\mu_s\parallel\mu_r\parallel|\mu_s-\mu_r|]$ captures the candidate fusion states; $r_{\mathrm{rel}}=[|\mu_a-\mu_v|\parallel\mu_a\odot\mu_v]$ describes cross-modal agreement and disagreement; and $r_{\mathrm{route}}=[\gamma_a\parallel\gamma_v\parallel c_{av}\parallel\Delta_{av}]$ contains the verification-guided routing information. By integrating these descriptors, $C_f$ can explicitly differentiate whether the aggregated evidence originates from cross-modal consensus or a fallback under conflict.

\begin{table*}[!t]
\centering
\small
\setlength{\tabcolsep}{0.75pt}
\begin{tabular*}{\textwidth}{@{\extracolsep{\fill}}l *{10}{c}@{}}
\toprule
\multirow{2}{*}{Method}
  & \multicolumn{5}{c}{D-Vlog}
  & \multicolumn{5}{c}{LMVD} \\
\cmidrule(lr){2-6} \cmidrule(lr){7-11}
  & Acc$\uparrow$ & Prec$\uparrow$ & Rec$\uparrow$ & F1$\uparrow$ & Avg$\uparrow$
  & Acc$\uparrow$ & Prec$\uparrow$ & Rec$\uparrow$ & F1$\uparrow$ & Avg$\uparrow$ \\
\midrule
\methodvenue{KNN}{\ddagger}{EMBC'17}
  & 60.38$\pm$1.42 & 61.41$\pm$1.32 & 85.64$\pm$4.48 & 71.47$\pm$1.26 & 69.72
  & 56.83$\pm$1.64 & 57.43$\pm$1.52 & 50.92$\pm$4.44 & 53.92$\pm$2.97 & 54.77 \\
\methodvenue{Bi-LSTM}{\ddagger}{AVEC'19}
  & 64.47$\pm$2.60 & 67.68$\pm$4.34 & 75.34$\pm$4.97 & 71.10$\pm$0.36 & 69.65
  & 66.85$\pm$1.92 & 65.81$\pm$3.58 & 70.33$\pm$4.79 & 67.83$\pm$0.70 & 67.71 \\
\methodvenue{TBN}{\ddagger}{ICCV'19}
  & 63.21$\pm$0.47 & 69.99$\pm$4.28 & 65.31$\pm$8.54 & 67.16$\pm$2.61 & 66.42
  & 67.94$\pm$1.76 & 67.06$\pm$2.92 & 70.33$\pm$3.96 & 68.56$\pm$1.35 & 68.47 \\
\methodvenue{STST}{\ddagger}{DCN'24}
  & 61.79$\pm$0.94 & 64.67$\pm$3.34 & 77.51$\pm$15.26 & 69.77$\pm$4.77 & 68.44
  & 67.76$\pm$1.09 & 69.20$\pm$2.65 & 64.01$\pm$7.20 & 66.23$\pm$3.03 & 66.80 \\
\methodvenue{TFN}{\ddagger}{EMNLP'17}
  & 67.14$\pm$1.09 & \textbf{72.38$\pm$1.22} & 70.19$\pm$3.08 & 71.23$\pm$1.43 & 70.23
  & 63.93$\pm$1.89 & 64.08$\pm$2.25 & 62.64$\pm$1.10 & 63.34$\pm$1.59 & 63.50 \\
\methodvenue{DepTrans}{\ddagger}{AAAI'22}
  & 62.89$\pm$4.23 & 64.43$\pm$5.58 & 84.82$\pm$13.37 & 72.54$\pm$1.09 & 71.17
  & 61.93$\pm$3.01 & 60.36$\pm$4.19 & 72.16$\pm$13.43 & 65.08$\pm$3.52 & 64.88 \\
\methodvenue{TAMFN}{\ddagger}{TNSRE'23}
  & 67.45$\pm$2.45 & 68.08$\pm$2.50 & 82.93$\pm$0.81 & 74.75$\pm$1.25 & 73.30
  & 70.49$\pm$0.55 & \underline{71.15$\pm$2.73} & 68.86$\pm$5.19 & 69.84$\pm$1.30 & 70.09 \\
\methodvenue{DepMamba}{\ddagger}{ICASSP'25}
  & \underline{68.87$\pm$1.89} & 68.19$\pm$1.85 & \underline{86.99$\pm$0.81} & 76.44$\pm$1.02 & 75.12
  & \underline{72.13$\pm$1.09} & 70.18$\pm$1.66 & \textbf{76.56$\pm$2.54} & \underline{73.20$\pm$1.01} & \underline{73.02} \\
\methodvenue{DEP-Former}{*}{TCSVT'25}
  & 68.24$\pm$3.14 & 66.82$\pm$2.70 & \textbf{90.24$\pm$1.63} & \underline{76.75$\pm$1.75} & \underline{75.51}
  & 71.77$\pm$2.21 & 70.98$\pm$2.56 & 73.26$\pm$3.36 & 72.06$\pm$2.18 & 72.02 \\
\methodvenue{DepFormer}{*}{MM'25}
  & 67.14$\pm$1.96 & 67.21$\pm$1.82 & 85.09$\pm$8.30 & 74.93$\pm$2.75 & 73.59
  & 69.22$\pm$3.11 & 69.97$\pm$4.20 & 67.03$\pm$1.10 & 68.45$\pm$2.55 & 68.67 \\
\methodvenue{CAF-Mamba}{*}{ICASSP'26}
  & 65.72$\pm$0.98 & 67.20$\pm$0.13 & 79.95$\pm$3.29 & 73.00$\pm$1.38 & 71.47
  & 71.95$\pm$2.07 & 70.04$\pm$1.51 & \underline{76.19$\pm$4.96} & 72.94$\pm$2.60 & 72.78 \\
\midrule
\methodvenue{Unc.-Aware}{\dagger}{CVPR'24}
  & \underline{68.87$\pm$1.42} & 69.91$\pm$3.38 & 82.11$\pm$6.14 & 75.34$\pm$1.09 & 74.06
  & 70.13$\pm$2.46 & 68.42$\pm$2.89 & 74.36$\pm$1.68 & 71.25$\pm$1.92 & 71.04 \\
\methodvenue{TMC-style}{\dagger}{TPAMI'23}
  & 66.98$\pm$1.25 & 70.69$\pm$1.23 & 73.71$\pm$4.09 & 72.12$\pm$1.73 & 70.87
  & 71.95$\pm$0.63 & 70.32$\pm$2.46 & 75.82$\pm$4.40 & 72.86$\pm$0.78 & 72.74 \\
\methodvenue{Gated MoE}{\dagger}{NeurIPS'24}
  & 68.40$\pm$0.47 & 68.92$\pm$2.12 & 83.47$\pm$7.90 & 75.30$\pm$2.08 & 74.02
  & 69.76$\pm$0.83 & 69.25$\pm$1.57 & 70.70$\pm$4.58 & 69.89$\pm$1.68 & 69.90 \\
\methodvenue{ModDrop}{\dagger}{MICCAI'25}
  & 68.55$\pm$1.44 & 70.02$\pm$4.35 & 81.57$\pm$10.10 & 74.92$\pm$2.41 & 73.77
  & 71.95$\pm$1.14 & 69.91$\pm$1.11 & \textbf{76.56$\pm$2.77} & 73.06$\pm$1.36 & 72.87 \\
\midrule
\textbf{VeriFuse (Ours)}
  & \textbf{71.54$\pm$1.91} & \underline{70.84$\pm$2.83} & \underline{86.99$\pm$2.93} & \textbf{78.02$\pm$0.66} & \textbf{76.85}
  & \textbf{74.32$\pm$2.50} & \textbf{74.11$\pm$4.08} & 74.73$\pm$2.20 & \textbf{74.35$\pm$1.78} & \textbf{74.37} \\
\bottomrule
\end{tabular*}
\caption{Comparison with existing methods on D-Vlog and LMVD. Higher values indicate better performance for all metrics. Bold indicates the best result, and underlining denotes the second-best. $^\ddagger$ Results obtained from the DepMamba paper. $^*$ Reproduced from public implementations. $^\dagger$ Adapted to our common temporal encoder and evaluation protocol.}
\label{tab:main-comparison}
\end{table*}

\subsection{Training Objective}
VeriFuse is optimized end-to-end with final prediction, unimodal supervision, and sample-consistency objectives:
\begin{equation}
    \mathcal{L} = \mathcal{L}_{cls} + \lambda_{uni}\mathcal{L}_{uni} 
    + \lambda_{sc}\mathcal{L}_{sc},
\label{eq:loss-full}
\end{equation}

The three terms are defined below.
\paragraph{Classification Loss.}
$\mathcal{L}_{cls}=\operatorname{CE}(\hat{y},y)$ is the cross-entropy loss between the final prediction $\hat{y}$ and the ground-truth depression label $y$.

\paragraph{Unimodal Supervision.}
To make the reliability-weighted fallback estimate discriminative, we apply auxiliary supervision to each modality-specific latent mean:
\begin{equation}
    \mathcal{L}_{uni} = \sum_{m \in \{a,v\}} \operatorname{CE}(\hat{y}_m, y),
\label{eq:uni-loss}
\end{equation}
where $\hat{y}_m=C_m(\mu_m)$ is the unimodal prediction for modality $m$.

\paragraph{Sample-Consistency Regularization.}
To improve consistency under latent perturbations, we draw stochastic samples using the reparameterization trick, $z_m=\mu_m+\Sigma_m^{1/2}\epsilon$ with $\epsilon\sim\mathcal{N}(0,I)$, and penalize the difference between predictions from sampled and deterministic latent representations:
\begin{equation}
    \mathcal{L}_{sc} = \sum_{m\in\{a,v\}} \mathcal{D}\!\left( C_m(z_m),\, C_m(\mu_m) \right),
\label{eq:sample-consistency}
\end{equation}
where $\mathcal{D}(\cdot,\cdot)$ is the symmetric KL divergence between the two predictive distributions.

Together, these terms support discriminative modality-specific evidence and perturbation-consistent predictions for compatibility-guided adaptive fusion.
\section{Experiments}
\subsection{Experimental Setup}
\subsubsection{Datasets}
We evaluate VeriFuse on two in-the-wild multimodal benchmarks for binary depression classification, D-Vlog~\cite{yoon2022dvlog} and LMVD~\cite{he2026lmvd}, both collected from social-media vlogs. To ensure a direct and fair comparison with prior work, we strictly adopt the experimental protocol of DepMamba~\cite{ye2025depmamba}, including its released data splits, pre-extracted features, and preprocessing for both datasets. We use pre-extracted features in place of raw video: 68 facial landmarks for the visual stream, and OpenSMILE descriptors (D-Vlog) or VGGish embeddings (LMVD) for the audio stream. Full statistics and preprocessing rules are detailed in Appendix A.
\subsubsection{Baselines}
To demonstrate the effectiveness of our framework, we evaluate it against a wide range of state-of-the-art multimodal depression detection models. These models include KNN~\cite{pampouchidou2017facial}, Bi-LSTM~\cite{yin2019hierarchical}, TBN~\cite{kazakos2019epicfusion}, STST~\cite{tao2024stft}, TFN~\cite{zadeh2017tfn}, DepTrans~\cite{yoon2022dvlog}, TAMFN~\cite{zhou2023tamfn}, and DepMamba~\cite{ye2025depmamba}, as well as DEP-Former~\cite{ye2025depformer}, DepFormer~\cite{liu2025depformer}, and CAF-Mamba~\cite{11465117}. We further adapt four representative adaptive fusion mechanisms, namely Uncertainty-Aware fusion~\cite{gao2024eau}, Dynamic Evidential Fusion (TMC-style)~\cite{han2023dynamic}, Mixture-of-Experts fusion~\cite{han2024fusemoe}, and Modality Dropout~\cite{gu2025moddrop}. See Appendix B for details.
\subsubsection{Implementation Details}
VeriFuse is implemented in PyTorch and optimized with AdamW on one NVIDIA RTX 4090 GPU. We report the mean and standard deviation over three runs with different seeds and select checkpoints using validation Avg. Architecture, optimization, model-selection, and reproducibility details are provided in Appendix C.
\subsubsection{Evaluation Metrics}
We report Accuracy (Acc), Precision (Prec), Recall (Rec), F1-score, and $\mathrm{Avg}=(\mathrm{Acc}+\mathrm{Prec}+\mathrm{Rec}+\mathrm{F1})/4$. Details are in Appendix D.
\subsection{Comparison with Existing Methods}
Table~\ref{tab:main-comparison} shows that VeriFuse achieves the best Acc, F1, and Avg on D-Vlog and the best Acc, Prec, F1, and Avg on LMVD, surpassing the strongest prior results by 2.67/1.27/1.34 and 2.19/2.96/1.15/1.35 points, respectively. Although VeriFuse trails TFN on D-Vlog precision (70.84 vs.\ 72.38) and DepMamba on LMVD recall (74.73 vs.\ 76.56), it achieves higher F1 and Avg on both datasets, indicating a more balanced performance profile across the reported metrics. To isolate compatibility-aware routing under a common encoder, we adapt four fusion rules; their best members (Uncertainty-Aware on D-Vlog, Modality Dropout on LMVD) still trail ours by 2.79 and 1.50 Avg and do not match our F1. Although these methods model reliability or adapt modality contributions, they do not explicitly verify cross-modal compatibility or route between consensus and fallback candidates. This consistent lead supports our verify-before-fuse design: by verifying cross-modal compatibility through the CMCV gate before fusion and falling back to a reliability-weighted estimate when audio and visual cues disagree, VeriFuse maintains balanced performance under noisy and conflicting in-the-wild conditions.
\subsection{Ablation Study}
We next ablate the contributions of the temporal encoder, the verify-before-fuse mechanism, and the training objective to the gains in Table~\ref{tab:main-comparison}. All ablation results are reported as the mean $\pm$ standard deviation over three runs.
\subsubsection{Temporal Evidence Encoder Ablation}
Table~\ref{tab:temporal-ablation} evaluates the three components of the temporal evidence encoder. The first row bypasses the temporal blocks and uses masked mean pooling. The full encoder achieves the best Acc and F1 on both datasets. Removing MSC, MSA, and ASP reduces F1 by 2.56, 0.47, and 3.48 points on D-Vlog, and by 3.90, 3.20, and 3.79 points on LMVD, respectively. Replacing the complete encoder with mean pooling causes the largest degradation on LMVD, lowering Acc/F1 by 8.02/11.89 points. These results indicate that local modeling, long-range context, and attentive temporal statistics provide complementary evidence, each capturing a distinct temporal scale.
\begin{table}[t]
\centering
\small
\setlength{\tabcolsep}{0pt}
\begin{tabular*}{\columnwidth}{@{\extracolsep{\fill}}ccc cccc@{}}
\toprule
\multirow{2}{*}{MSC} & \multirow{2}{*}{MSA} & \multirow{2}{*}{ASP}
  & \multicolumn{2}{c}{D-Vlog} & \multicolumn{2}{c}{LMVD} \\
\cmidrule(lr){4-5}\cmidrule(lr){6-7}
  & & & Acc$\uparrow$ & F1$\uparrow$ & Acc$\uparrow$ & F1$\uparrow$ \\
\midrule
\xmark & \xmark & \xmark & 67.14$\pm$2.2 & 75.10$\pm$0.4 & 66.30$\pm$0.8 & 62.46$\pm$1.1 \\
\xmark & \cmark & \cmark & 68.40$\pm$1.7 & 75.46$\pm$1.1 & 70.49$\pm$1.5 & 70.45$\pm$0.5 \\
\cmark & \xmark & \cmark & 69.97$\pm$0.7 & 77.55$\pm$0.7 & 70.31$\pm$2.1 & 71.15$\pm$1.6 \\
\cmark & \cmark & \xmark & 66.67$\pm$1.4 & 74.54$\pm$2.0 & 70.67$\pm$1.8 & 70.56$\pm$2.0 \\
\midrule
\cmark & \cmark & \cmark & \textbf{71.54$\pm$1.9} & \textbf{78.02$\pm$0.7}
  & \textbf{74.32$\pm$2.5} & \textbf{74.35$\pm$1.8} \\
\bottomrule
\end{tabular*}
\caption{Ablation of the temporal evidence encoder.}
\label{tab:temporal-ablation}
\end{table}

\begin{table}[t]
\centering
\small
\setlength{\tabcolsep}{0pt}
\begin{tabular*}{\columnwidth}{@{\extracolsep{\fill}}cccc cccc@{}}
\toprule
\multirow{2}{*}{GE} & \multirow{2}{*}{CMCV} & \multirow{2}{*}{AF} & \multirow{2}{*}{FSAP}
  & \multicolumn{2}{c}{D-Vlog}
  & \multicolumn{2}{c}{LMVD} \\
\cmidrule(lr){5-6}\cmidrule(lr){7-8}
  & & & & Acc$\uparrow$ & F1$\uparrow$ & Acc$\uparrow$ & F1$\uparrow$ \\
\midrule
\xmark & \xmark & \xmark & \xmark & 67.77$\pm$3.1 & 76.75$\pm$1.8 & 71.95$\pm$2.7 & 73.30$\pm$1.2 \\
\cmark & \xmark & \xmark & \xmark & 66.67$\pm$2.6 & 75.67$\pm$0.9 & 70.86$\pm$1.4 & 71.73$\pm$1.4 \\
\cmark & \xmark & \cmark & \cmark & 66.51$\pm$2.5 & 75.47$\pm$2.9 & 72.50$\pm$1.1 & 71.85$\pm$1.8 \\
\cmark & \cmark & \xmark & \cmark & 66.51$\pm$1.4 & 75.57$\pm$2.4 & 73.04$\pm$3.0 & 72.20$\pm$3.7 \\
\cmark & \cmark & \cmark & \xmark & 67.61$\pm$1.8 & 76.09$\pm$1.5 & 70.67$\pm$2.8 & 70.72$\pm$1.6 \\
\midrule
\cmark & \cmark & \cmark & \cmark
  & \textbf{71.54$\pm$1.9} & \textbf{78.02$\pm$0.7}
  & \textbf{74.32$\pm$2.5} & \textbf{74.35$\pm$1.8} \\
\bottomrule
\end{tabular*}
\caption{Ablation of the verify-before-fuse mechanism.}
\label{tab:component-ablation}
\end{table}
\subsubsection{Verify-Before-Fuse Mechanism Ablation}
Table~\ref{tab:component-ablation} evaluates GE, CMCV, AF, and FSAP. The complete model achieves the best Acc and F1 on both datasets. Setting the verification coefficient to $c_{av}=0.5$ for all samples (w/o CMCV) reduces Acc by 5.03/1.82 points on D-Vlog/LMVD, although its D-Vlog F1 remains close to that of the full model (75.47 versus 78.02). Removing AF lowers Acc/F1 by 5.03/2.45 points on D-Vlog and 1.28/2.15 points on LMVD; removing FSAP yields reductions of 3.93/1.93 and 3.65/3.63 points, respectively. Gaussian evidence alone also underperforms the complete mechanism on both metrics. Together, the two metrics show that the gain arises from the complete verification, adaptive fusion, and fusion-state-aware prediction pipeline rather than Gaussian evidence estimation alone.

\begin{table}[t]
\centering
\small
\setlength{\tabcolsep}{0pt}
\begin{tabular*}{\columnwidth}{@{\extracolsep{\fill}}cc cccc@{}}
\toprule
\multirow{2}{*}{$\mathcal{L}_{uni}$} & \multirow{2}{*}{$\mathcal{L}_{sc}$}
  & \multicolumn{2}{c}{D-Vlog} & \multicolumn{2}{c}{LMVD} \\
\cmidrule(lr){3-4}\cmidrule(lr){5-6}
  & & Acc$\uparrow$ & F1$\uparrow$ & Acc$\uparrow$ & F1$\uparrow$ \\
\midrule
\xmark & \cmark & 67.14$\pm$2.6 & 76.65$\pm$1.7 & 71.58$\pm$0.6 & 70.14$\pm$1.9 \\
\cmark & \xmark & 69.03$\pm$3.4 & 77.41$\pm$0.7 & 72.31$\pm$0.8 & 72.21$\pm$2.0 \\
\xmark & \xmark & 67.61$\pm$2.9 & 77.02$\pm$1.8 & 69.76$\pm$0.8 & 68.88$\pm$1.0 \\
\midrule
\cmark & \cmark & \textbf{71.54$\pm$1.9} & \textbf{78.02$\pm$0.7} & \textbf{74.32$\pm$2.5} & \textbf{74.35$\pm$1.8} \\
\bottomrule
\end{tabular*}
\caption{Ablation of the training objective.}
\label{tab:loss-ablation}
\end{table}

\subsubsection{Training Objective Ablation}
Table~\ref{tab:loss-ablation} evaluates the two auxiliary terms. Removing unimodal supervision reduces F1 by 1.37 and 4.21 points on D-Vlog and LMVD, respectively, indicating that the fallback requires modality-specific estimates that remain independently discriminative. Removing sample consistency produces smaller but consistent F1 reductions of 0.61 and 2.14 points on D-Vlog and LMVD. Disabling both terms also underperforms the complete objective. The two losses therefore serve different roles: unimodal supervision preserves useful fallback experts, while sample consistency stabilizes predictions under latent sampling.
\begin{figure}[t]
    \centering
    \includegraphics[width=\linewidth]{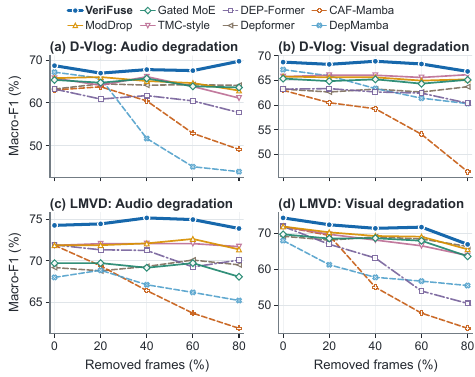}
    \caption{Macro-F1 under progressive single-modality degradation. VeriFuse remains comparatively stable across most settings, indicating improved robustness to degraded audio or visual evidence (mean over three runs).}
    \label{fig:controlled-temporal-removal}
\end{figure}
\begin{figure*}[t]
    \centering
    \includegraphics[width=\textwidth]{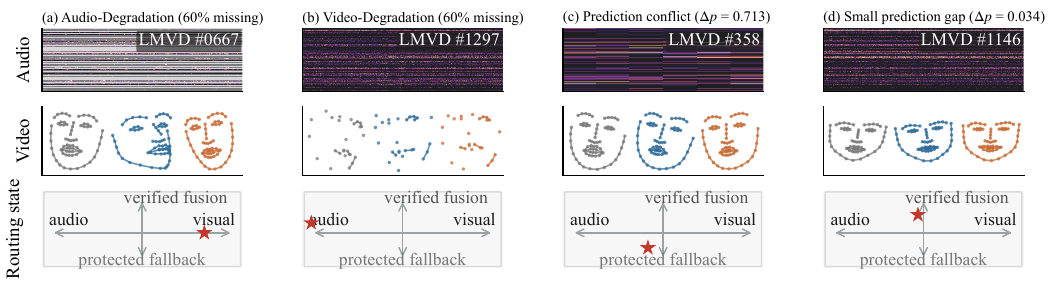}
    \caption{Representative VeriFuse routing cases on LMVD: (a) controlled audio
    weakening, (b) controlled landmark removal, (c) clean but conflicting
    modality estimates, and (d) clean compatible estimates.}
    \label{fig:case-study}
\end{figure*}
\subsection{In-depth Analysis}
To further investigate the effectiveness of VeriFuse, we conduct in-depth analyses by exploring the following key questions. Analysis protocols are detailed in Appendix F.
\paragraph{Q1. How robust is VeriFuse to single-modality degradation?}
We evaluate robustness to single-modality degradation (Figure~\ref{fig:controlled-temporal-removal}) by retaining a progressively shorter contiguous window from one modality while keeping the other intact. We report macro-F1 rather than the benchmark's binary F1, as it weights both classes equally and is more sensitive to per-class degradation. VeriFuse remains comparatively robust: its macro-F1 shifts by at most 7.4 points (LMVD visual) and by under 2 points on the other three panels even when 80\% of one stream's frames are removed, whereas DepMamba and CAF-Mamba lose 3--23 and 10--28 points, respectively, under the same degradation. These results indicate that VeriFuse is robust to data degradation, consistent with its design of reducing reliance on cross-modal consensus when compatibility weakens and shifting fusion toward a reliability-weighted fallback.

\paragraph{Q2. Can individual routing decisions be interpreted?}
Figure~\ref{fig:case-study} shows that VeriFuse's routing decisions can be interpreted through its two-stage structure. In the controlled cases (a--b), degrading one modality shifts the fallback weights toward the intact stream, linking the fallback direction to relative modality reliability. In the clean cases (c--d), conflicting modality estimates receive more fallback mass, whereas compatible estimates retain greater reliance on consensus. Thus, $c_{av}$ explains how much cross-modal consensus is trusted, while $\gamma_a$ and $\gamma_v$ explain how fallback weight is distributed between modalities. Q3--Q4 test whether these relationships persist across the full test set.

\paragraph{Q3. Is cross-modal conflict associated with greater fallback use?}
\begin{figure}[t]
    \centering
    \includegraphics[width=\linewidth]{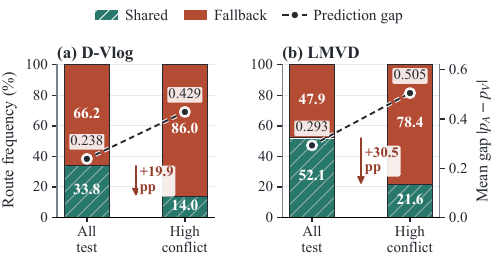}
    \caption{Conflict-conditioned routing on (a) D-Vlog and (b) LMVD. High-conflict samples exhibit larger prediction gaps and more frequent fallback.}
    \label{fig:conflict-fallback}
\end{figure}
Figure~\ref{fig:conflict-fallback} compares the full test set with the top-20\% stratum defined by the disagreement of VeriFuse's fixed unimodal heads. The mean prediction gap rises from 0.238 to 0.429 on D-Vlog and from 0.293 to 0.505 on LMVD, while fallback routing ($c_{av}<0.5$) increases by 19.9 and 30.5 percentage points. High conflict is therefore accompanied by greater fallback use on both datasets, which is the response intended by compatibility verification. Because this stratum is model-conditioned, it diagnoses the mechanism only and is never used for cross-method comparison.

\paragraph{Q4. How do compatibility and relative dispersion shape routing?}
\begin{figure}[t]
    \centering
    \includegraphics[width=\linewidth]{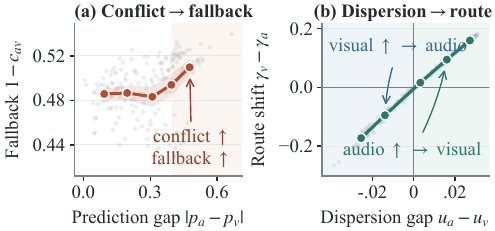}
    \caption{Sample-level routing response on LMVD: (a) conflict is associated
    with fallback mass; (b) relative latent dispersion is associated with fallback
    direction.}
    \label{fig:sample-routing}
\end{figure}
Figure~\ref{fig:sample-routing} examines two continuous routing decisions for each sample: how much fusion relies on fallback and which modality fallback emphasizes. Unlike Q3's discrete route-frequency comparison, panel (a) relates the prediction gap to fallback mass $1-c_{av}$. The highest-conflict bin has greater fallback mass than the lowest, indicating that stronger conflict is associated with reduced reliance on consensus. Panel (b) relates the dispersion gap to fallback direction: when $u_a-u_v>0$, audio is more dispersed and $\gamma_v-\gamma_a>0$, indicating that fallback favors visual; when the signs reverse, it favors audio.  Together, these results indicate that fallback magnitude tracks cross-modal conflict, while modality preference tracks relative dispersion.
\section{Conclusion}
We presented VeriFuse, a Verify-Before-Fuse framework that evaluates whether cross-modal evidence supports integration before fusion. VeriFuse models modality-specific evidence as Gaussian distributions, evaluates cross-modal consistency through variance-normalized disagreement, and uses the resulting verification coefficient to route between a reliability-weighted consensus and fallback. Fusion-State-Aware Prediction further leverages the verified fusion state for depression recognition. Experiments on D-Vlog and LMVD show state-of-the-art performance. Ablations support the contributions of the key components. Controlled degradation tests demonstrate robustness to unreliable evidence, while case studies and routing analyses show how VeriFuse adapts to unreliable or incompatible modalities.
\section*{Ethical Statement}
VeriFuse studies binary depression classification using publicly released
multimodal behavioral datasets under their established usage protocols; it is
not intended for clinical diagnosis. Performance may vary across populations,
and any high-stakes deployment requires further clinical validation, ethical
review, and informed user consent.
\begingroup
\small
\bibliography{aaai2027}
\endgroup

\clearpage
\appendix
\section{Dataset and Preprocessing Details}
\label{app:data}
This section summarizes the two datasets, their fixed partitions, and the
pre-extracted features and preprocessing used throughout the experiments. Our
study uses only the pre-extracted representations made available through the
dataset providers; all experiments operate on the features described below.

\paragraph{D-Vlog.}
D-Vlog~\cite{yoon2022dvlog} contains 961 YouTube vlogs (approximately
160 hours) for binary depression detection. The recordings capture spontaneous
non-verbal behavior under unconstrained conditions, including changes in
illumination, occlusion, and acoustic noise. We use the released OpenSMILE
low-level descriptors for audio and 68-point 2D facial landmarks for video. We
use the official train, validation, and test partitions in
Table~\ref{tab:appendix-data}.

\paragraph{LMVD.}
LMVD~\cite{he2026lmvd} contains 1,823 vlogs (approximately 214 hours) from
1,475 participants across Sina Weibo, Bilibili, TikTok, and YouTube. The
released representation includes VGGish audio embeddings and several visual
feature types. Following the comparison setting used by DepMamba, we use
VGGish embeddings for audio and only the 68-point 2D facial landmarks for
video. We adopt the fixed train, validation, and test manifest released with
that comparison pipeline, yielding the partition sizes in
Table~\ref{tab:appendix-data}.

\begin{center}
\small
\setlength{\tabcolsep}{2.8pt}
\renewcommand{\arraystretch}{1.08}
\begin{tabularx}{\linewidth}{@{}lrrrXX@{}}
\toprule
Dataset & Train & Val. & Test & Audio & Visual \\
\midrule
D-Vlog & 647 & 102 & 212 & OpenSMILE LLDs & 68-point 2D landmarks \\
LMVD & 1458 & 182 & 183 & VGGish embeddings & 68-point 2D landmarks \\
\bottomrule
\end{tabularx}
\captionof{table}{Fixed dataset partitions and input features.}
\label{tab:appendix-data}
\end{center}

\paragraph{Feature preprocessing.}
Audio and visual sequences are processed independently and converted to a
fixed length of 256 steps. Longer sequences are uniformly resampled over their
full temporal extent, whereas shorter sequences are zero-padded; non-finite
feature entries are replaced with zeros during loading. A binary temporal mask
marks retained or observed steps as valid and padded steps as invalid.
Normalization is performed separately for each modality and feature dimension
using the mean and standard deviation of valid steps from the training
partition only. These statistics are then frozen and applied to the training,
validation, and test partitions, with each feature standardized as
$(x-\mu)/(\sigma+10^{-6})$. The mask is propagated through the multi-scale
temporal convolution, global self-attention, and attentive statistics pooling,
ensuring that padded positions do not contribute to the video-level
representation. It therefore represents temporal padding rather than a
separate detector of feature-extraction failures.

\section{Comparison Baselines}
\label{app:baselines}
We compare VeriFuse with a broad set of audio--visual depression baselines,
including established benchmark methods, recent task-specific architectures,
and representative adaptive fusion strategies. Collectively,
they span conventional temporal modeling, explicit and attention-based
cross-modal interaction, state-space sequence modeling, and strategies for
uncertain or incomplete modalities. We introduce each baseline below in the
same order as Table~1 of the main paper. The final four strategies are
instantiated with the same Temporal Evidence Encoders and classifier, enabling
a controlled comparison of their fusion rules with compatibility-guided
routing.

\paragraph{KNN~\cite{pampouchidou2017facial}.}
KNN provides a non-parametric reference by combining audio- and visual-side
nearest-neighbor decisions at the decision level.

\paragraph{Bi-LSTM~\cite{yin2019hierarchical}.}
Bi-LSTM uses a hierarchical bidirectional recurrent architecture to model
multimodal temporal cues at multiple levels.

\paragraph{TBN~\cite{kazakos2019epicfusion}.}
The Temporal Binding Network performs mid-level fusion within a local temporal
window before aggregation, allowing audio and visual cues with small temporal
offsets to interact.

\paragraph{STST~\cite{tao2024stft}.}
The Spatio-Temporal Squeeze Transformer combines spatio-temporal feature
extraction with Transformer encoding and produces the final video-level
decision through voting.

\paragraph{TFN~\cite{zadeh2017tfn}.}
The Tensor Fusion Network constructs an augmented outer-product tensor that
retains unimodal terms and explicit multiplicative cross-modal interactions.

\paragraph{DepTrans~\cite{yoon2022dvlog}.}
DepTrans projects the acoustic and visual sequences into a shared latent space,
exchanges information through cross-modal attention, and temporally aggregates
the attended representations for depression classification.

\paragraph{TAMFN~\cite{zhou2023tamfn}.}
TAMFN combines global temporal convolution for modality-specific context,
intermodal feature extraction, and time-aware multimodal fusion.

\paragraph{DepMamba~\cite{ye2025depmamba}.}
DepMamba combines convolutional local modeling with bidirectional Mamba blocks
and progressively fuses audio--visual information through collaborative and
enhanced state-space modules.

\paragraph{DEP-Former~\cite{ye2025depformer}.}
DEP-Former encodes the concatenated audio--visual sequence and the two
modality-specific sequences in parallel, then exchanges information between
the resulting representations through cross-attention.

\paragraph{DepFormer~\cite{liu2025depformer}.}
DepFormer applies two directed cross-attention blocks after modality-specific
recurrent encoding to model audio-to-visual and visual-to-audio interactions.

\paragraph{CAF-Mamba~\cite{11465117}.}
CAF-Mamba couples modality-specific Mamba encoders with a cross-modal
interaction stream and adaptive-attention fusion before final sequence
modeling.

\paragraph{Uncertainty-Aware~\cite{gao2024eau}.}
This strategy derives a Dirichlet uncertainty from each modality-level
prediction and weights the audio and visual predictions according to their
estimated reliability.

\paragraph{TMC-style~\cite{han2023dynamic}.}
This strategy converts each modality prediction into an evidential opinion and
combines the two opinions through Dempster--Shafer aggregation.

\paragraph{Gated MoE~\cite{han2024fusemoe}.}
This strategy treats the audio and visual predictions as two experts and uses a
learned softmax gate to assign sample-dependent combination weights.

\paragraph{ModDrop~\cite{gu2025moddrop}.}
This strategy stochastically removes a modality representation during training,
encouraging the shared classifier to remain effective when one stream is
unavailable.

Together, these baselines cover diverse temporal backbones, cross-modal
interaction mechanisms, and treatments of unreliable modalities.
Appendix~\ref{app:implementation} separately documents their local
configurations and the common evaluation procedure.

\section{Implementation Details}
\label{app:implementation}
This section documents model and training configurations, baseline setups, and
the computing environment used to produce the reported results.

\paragraph{Model configuration.}
VeriFuse adopts a compact architecture whose per-dataset hyperparameters are
listed in Table~\ref{tab:appendix-config}. It uses a single temporal block with
multi-scale convolution kernels $\{3,5,9\}$ and four attention heads. Its hidden
and latent dimensions are 96 on D-Vlog and 64 on LMVD. The learning rate,
dropout, fusion temperature $\tau_f$, and sample-consistency weight
$\lambda_{sc}$ are dataset-specific; the temporal architecture and the
remaining routing and objective settings are shared. The unimodal-supervision
term is active throughout training, whereas the sample-consistency term starts
at epoch 2 and is linearly warmed up over six epochs.

\begin{center}
\small
\setlength{\tabcolsep}{3.2pt}
\renewcommand{\arraystretch}{1.05}
\begin{tabular}{lcc}
\toprule
Configuration & D-Vlog & LMVD \\
\midrule
Hidden dimension & 96 & 64 \\
Latent dimension & 96 & 64 \\
Dropout & 0.20 & 0.30 \\
Learning rate & $1\times10^{-3}$ & $7\times10^{-4}$ \\
Minimum learning rate & $1\times10^{-5}$ & $1\times10^{-5}$ \\
Maximum sequence length & 256 & 256 \\
Batch size & 32 & 32 \\
Maximum epochs & 40 & 40 \\
Weight decay & $1\times10^{-4}$ & $1\times10^{-4}$ \\
Temporal blocks & 1 & 1 \\
Convolution kernels & $\{3,5,9\}$ & $\{3,5,9\}$ \\
Attention heads & 4 & 4 \\
$\tau_f$ & 0.70 & 0.90 \\
$g_{\min}$ & 0.25 & 0.25 \\
$\rho$ & 0.75 & 0.75 \\
$\lambda_c$ & 1.00 & 1.00 \\
$\tau_c$ & 1.00 & 1.00 \\
$\lambda_{uni}$ & 0.30 & 0.30 \\
$\lambda_{sc}$ & 0.05 & 0.03 \\
Sample-consistency start epoch & 2 & 2 \\
Sample-consistency warm-up epochs & 6 & 6 \\
Gradient-norm limit & 1.0 & 1.0 \\
Early-stopping patience & 10 & 10 \\
Validation monitor & Avg & Avg \\
\bottomrule
\end{tabular}
\captionof{table}{Dataset-specific VeriFuse configurations.}
\label{tab:appendix-config}
\end{center}

\paragraph{End-to-end computation.}
Algorithm~\ref{alg:verifuse} summarizes the computation shared by training and
inference. The prediction and routing path always uses the deterministic latent
means. Gaussian sampling is activated only during training to evaluate the
sample-consistency term; it does not introduce stochasticity into inference.
Equation numbers in the algorithm refer to the main paper.

\begin{algorithm}[H]
\caption{End-to-end VeriFuse training and inference.}
\label{alg:verifuse}
\small
\begin{algorithmic}[1]
\Require $X_a,X_v$; masks $M_a,M_v$; label $y$ (training only)
\Ensure Prediction $\hat y$; routing $(c_{av},\gamma_a,\gamma_v)$; loss $\mathcal L$ (training only)
\For{$m\in\{a,v\}$}
    \State Encode $X_m$ under $M_m$ and pool valid steps to obtain $h_m$
    \State $(\mu_m,\Sigma_m)\gets G_m(h_m)$; $\hat y_m\gets C_m(\mu_m)$
\EndFor
\State Compute $\Delta_{av}$ and $c_{av}$ \Comment{Eqs.~(6)--(7)}
\State Compute PoE consensus $(\mu_s,\Sigma_s)$ \Comment{Eq.~(8)}
\State Compute $u_m,p_m$ and fallback weights $[\gamma_a,\gamma_v]$
\State $\mu_r\gets\gamma_a\mu_a+\gamma_v\mu_v$ \Comment{Eq.~(9)}
\State $\mu_f\gets c_{av}\mu_s+(1-c_{av})\mu_r$ \Comment{Eq.~(10)}
\State Form $r_{\mathrm{state}},r_{\mathrm{rel}},r_{\mathrm{route}}$; predict $\hat y$ \Comment{Eq.~(11)}
\If{training}
    \State For each $m$, draw $\epsilon_m\sim\mathcal N(0,I)$ and set
    \Statex \hspace{\algorithmicindent}$z_m\gets\mu_m+\Sigma_m^{1/2}\epsilon_m$
    \State Compute $\mathcal L_{cls}$, then $\mathcal L_{uni}$ and $\mathcal L_{sc}$
        \Comment{Eqs.~(13)--(14)}
    \State Combine them as $\mathcal L$ and update with AdamW \Comment{Eq.~(12)}
\EndIf
\State \Return $\hat y,c_{av},\gamma_a,\gamma_v$ (and $\mathcal L$ during training)
\end{algorithmic}
\end{algorithm}

\paragraph{Training and evaluation protocol.}
All locally executed results use the fixed dataset partitions and evaluation
definitions of the main comparison. Within each run, we retain the checkpoint
with the highest validation Avg, where Avg is the mean of Accuracy, Precision,
Recall, and F1, and report its corresponding test performance. Dataset-specific
configurations are held fixed across the three runs, and the reported mean and
standard deviation aggregate all three. VeriFuse and the four controlled
fusion strategies use AdamW, cosine learning-rate decay, gradient-norm clipping
at 1.0, and early stopping with patience 10. Task-specific reproduced baselines
retain their model-specific optimization settings summarized below.

\paragraph{Baseline configurations.}
Table~\ref{tab:appendix-baseline-config} summarizes the implementations and
settings for the locally executed baselines. CAF-Mamba, DEP-Former, and
DepFormer are task-adapted reproductions ($^*$) that retain their defining
temporal and cross-modal architectures while operating on the fixed inputs and
partitions used in our comparison. CAF-Mamba retains the optimization recipe
specified by its public implementation; DEP-Former and DepFormer use the
task-adaptation settings reported in Table~\ref{tab:appendix-baseline-config}.
The four representative fusion strategies ($^\dagger$) use the same Temporal
Evidence Encoders and classifier as VeriFuse; only their fusion operations are
replaced as described in Appendix~\ref{app:baselines}.

\begin{center}
\small
\setlength{\tabcolsep}{4pt}
\renewcommand{\arraystretch}{1.08}
\begin{tabularx}{\columnwidth}{@{}l X@{}}
\toprule
Method & Implementation and settings used \\
\midrule
CAF-Mamba$^*$ & Bimodal public architecture; 80 epochs, batch size 16,
learning rate $10^{-4}$, Adam with ReduceLROnPlateau, and length-bucketed batching. \\
DEP-Former$^*$ & Public encoder and cross-attention core with learned input
projections and temporal mean pooling; AdamW, 40 epochs, batch size 32,
learning rate $10^{-3}$, cosine decay, and cross-entropy. \\
DepFormer$^*$ & Bimodal recurrent encoders with two directed cross-attention
blocks and validity-aware pooling; AdamW, 40 epochs, batch size 32, learning
rate $10^{-3}$, cosine decay, and cross-entropy plus focal loss ($\gamma=3$). \\
Unc.-Aware$^\dagger$ & Dirichlet uncertainty weighting of the two
modality-level predictions. \\
TMC-style$^\dagger$ & Dempster--Shafer aggregation of modality-level
evidential opinions. \\
Gated MoE$^\dagger$ & Learned two-expert softmax gate over the modality
predictions. \\
ModDrop$^\dagger$ & Representation-level modality dropout with probability
$0.3$ during training. \\
\bottomrule
\end{tabularx}
\captionof{table}{Configurations used for locally executed baselines. $^*$
denotes a task-adapted reproduction of a public architecture; the listed
optimizer settings are those used in our local execution. $^\dagger$ denotes a
representative fusion strategy instantiated with the same Temporal Evidence
Encoders.}
\label{tab:appendix-baseline-config}
\end{center}

\paragraph{Computing infrastructure and reproducibility.}
All local experiments were conducted on a single workstation with one NVIDIA
GeForce RTX\,4090 D GPU (24\,GB VRAM), 64 physical CPU cores (128 logical
processors), and 1\,TiB RAM, running Ubuntu\,22.04.
VeriFuse and the four controlled fusion strategies use Python\,3.11,
PyTorch\,2.6.0 with CUDA\,12.4, and the pinned dependencies provided in
\texttt{requirements.txt}; the task-specific public-code baselines use
environments compatible with their respective implementations.

\section{Evaluation Metrics}
\label{app:metrics}
Let TP, TN, FP, and FN denote the confusion-matrix entries with depression as
the positive class, and let $N=\mathrm{TP}+\mathrm{TN}+\mathrm{FP}+\mathrm{FN}$
denote the number of evaluated samples. The main comparison uses
\begin{equation}
\begin{aligned}
\mathrm{Acc}&=\frac{\mathrm{TP}+\mathrm{TN}}{N}, &
\mathrm{Prec}&=\frac{\mathrm{TP}}{\mathrm{TP}+\mathrm{FP}},\\
\mathrm{Rec}&=\frac{\mathrm{TP}}{\mathrm{TP}+\mathrm{FN}}, &
\mathrm{F1}&=\frac{2\,\mathrm{Prec}\,\mathrm{Rec}}
{\mathrm{Prec}+\mathrm{Rec}}.
\end{aligned}
\end{equation}

For consistency with Table~1 of the main paper, we summarize these four
metrics as
$\mathrm{Avg}=(\mathrm{Acc}+\mathrm{Prec}+\mathrm{Rec}+\mathrm{F1})/4$.
For transcribed baselines, Avg is calculated from the corresponding reported
means. The controlled single-modality degradation analysis additionally reports
$\mathrm{Macro\text{-}F1}=(\mathrm{F1}_{\mathrm{pos}}+
\mathrm{F1}_{\mathrm{neg}})/2$. This unweighted class-wise average treats the
depression and non-depression classes symmetrically and exposes class-specific
degradation that may be obscured by positive-class F1 alone.

Unless stated otherwise, local results are reported as mean $\pm$ sample
standard deviation over three independent training runs. The main comparison
uses Acc, Prec, Rec, F1, and Avg; the ablations use Acc and F1; and the
controlled degradation study uses Macro-F1.
\section{Mechanism Clarification}
\label{app:mechanism}
The main paper specifies how each quantity is computed. This section instead
explains how the routing quantities should be interpreted together, especially
when one modality degrades or the two modalities conflict.

\paragraph{Two complementary routing decisions.}
The verification coefficient $c_{av}$ and the fallback weights
$[\gamma_a,\gamma_v]$ answer different questions. The former determines how
much the final representation relies on the consensus candidate rather than the
fallback candidate. The latter determines how audio and visual evidence are
balanced within fallback. Both are derived from the modality-specific evidence,
but they enter the fusion rule in distinct roles. From Eq.~(10),
\begin{equation}
    \mu_f-\mu_s=(1-c_{av})(\mu_r-\mu_s).
\end{equation}

Thus, moving away from consensus requires both nonzero fallback mass
$1-c_{av}$ and a meaningful difference between the two candidates. A low
$c_{av}$ alone does not guarantee a large change in the fused representation,
and an unequal $[\gamma_a,\gamma_v]$ has limited effect when $c_{av}$ is high.

\paragraph{Algebraic routing properties.}
The released parameterization has several useful algebraic properties. Because
$\Sigma_a+\Sigma_v$ is positive definite, the normalized disagreement obeys
$\Delta_{av}\geq 0$. For $0\leq g_{\min}<1$, $\lambda_c>0$, and
$\tau_c>0$, Eq.~(7) gives
$g_{\min}<c_{av}<1$ and
\begin{equation}
\frac{\partial c_{av}}{\partial\Delta_{av}}
=-\frac{\lambda_c(c_{av}-g_{\min})(1-c_{av})}
{\tau_c(1-g_{\min})(1+\Delta_{av})}<0.
\end{equation}
Thus, compatibility decreases smoothly and monotonically as normalized
disagreement increases, while the consensus retains at least the prescribed
residual mass. The softmax in Eq.~(9) additionally ensures
$\gamma_a,\gamma_v>0$ and $\gamma_a+\gamma_v=1$, so $\mu_r$ is a convex
combination of the two modality means. Since $0<c_{av}<1$, $\mu_f$ is likewise
a convex combination of the consensus and fallback candidates. The routing
coefficients are therefore continuous and bounded, and fusion contains no hard
modality switch.

\paragraph{Distinct roles of consensus and fallback.}
The Product-of-Experts consensus $\mu_s$ in Eq.~(8) weights audio and visual
evidence separately in each latent dimension according to their precision.
The fallback estimate $\mu_r$ in Eq.~(9) instead uses one sample-level weight
per modality, obtained from its concentration and dispersion. The consensus
therefore seeks a shared estimate supported by both modalities, whereas
fallback provides a softer alternative when such agreement is not well
supported. Fallback is not a hard selection of one modality: because
$\gamma_a+\gamma_v=1$, it can retain evidence from both streams. In the
boundary case $\mu_s=\mu_r$, changing $c_{av}$ does not change $\mu_f$.
Equation~(11) still supplies the predictor with the fusion-state descriptors,
allowing it to distinguish how that representation was obtained.

\paragraph{Expected routing under different evidence conditions.}
Four cases clarify how the two decisions interact. \emph{(i) Compatible
modalities with similar reliability:} normalized disagreement is small,
$c_{av}$ is high, and consensus dominates. \emph{(ii) Compatible modalities
with asymmetric reliability:} the less reliable modality may have greater
dispersion without producing a large normalized disagreement. Consensus can
remain dominant, while its precision weighting and the fallback weights both
favor the more reliable modality. \emph{(iii) Conflicting modalities with
asymmetric reliability:} $c_{av}$ decreases and $[\gamma_a,\gamma_v]$ favors
the more reliable stream, producing the clearest shift away from unsupported
consensus. \emph{(iv) Conflicting modalities with similar reliability:}
fallback mass can increase while its direction remains nearly balanced. Hence,
single-modality degradation does not prescribe either pure fallback or a
one-hot modality weight. Its effect depends on whether it changes compatibility,
relative reliability, or both.

\paragraph{Connection to the routing analyses.}
Q2 visualizes $c_{av}$ and $[\gamma_a,\gamma_v]$ together for individual cases.
Q3 uses $c_{av}<0.5$ only as an analysis threshold to count
fallback-dominant samples; this threshold is not an inference-time decision
rule. Q4 then treats the two responses continuously, using $1-c_{av}$ as
fallback mass and $\gamma_v-\gamma_a$ as fallback direction. The analyses
therefore distinguish the amount of fallback from the modality preference
within fallback.

\section{Analysis Protocols}
\label{app:analysis}
This section specifies Q1--Q4 in the order used by the in-depth study. All
routing quantities are obtained from the same validation-selected checkpoints
used for the main evaluation.

\paragraph{Controlled temporal evidence removal.}
Q1 evaluates each validation-selected checkpoint without retraining at removal
ratios $r\in\{0,0.2,0.4,0.6,0.8\}$. For a modality with $L$ valid time steps,
we sample a start position and retain one contiguous window of length
$\max(1,\operatorname{round}((1-r)L))$. Target-modality evidence outside this
window is removed, while the other modality remains unchanged. Audio and video
are degraded separately. For each modality and ratio, a fixed corruption seed
ensures that all compared runs receive the same retained window for a given
sample. Figure~3 of the main paper reports the mean and sample standard
deviation of Macro-F1 over the three independently trained runs.

\paragraph{Qualitative routing cases.}
Q2 presents four illustrative LMVD cases from the seed-4096 run. A single
checkpoint is shown so that all case-level routing quantities come from one
model, rather than being averaged across models. Panel~(a) deterministically
mean-imputes 60\% of the audio
feature trajectories while leaving the video stream unchanged. Panel~(b)
deterministically mean-imputes 60\% of the 68 landmark trajectories while
leaving the audio stream unchanged. Panels~(c) and~(d) use clean inputs with
conflicting and compatible unimodal predictions, respectively. The controlled
changes are applied only at inference time and are used to expose the routing
response rather than to define a separate cross-method robustness benchmark.
For visual legibility, each LMVD video strip uses three fixed temporal windows
(5--35\%, 35--68\%, and 68--98\% of the sequence) and displays the frame that
maximizes the sum of the released OpenFace \texttt{success} and
\texttt{confidence} fields within each window. This deterministic display rule
does not alter the model input or routing statistics. The cases are a post-hoc
illustration of routing behavior, not a quantitative estimate of its frequency.

\paragraph{Conflict-conditioned routing.}
Q3 defines a high-conflict stratum separately for each validation-selected
checkpoint. We rank test samples by the absolute prediction gap between
VeriFuse's frozen unimodal heads and retain the highest 20\%. For each dataset,
we compare the full test set with this checkpoint-specific stratum, reporting
the mean prediction gap and the frequency of fallback-dominant routing
($c_{av}<0.5$). The prediction gap defines the stratum, whereas the routing
frequency is the diagnostic outcome. The displayed quantities are averaged
across the three runs. Because the subset is defined post hoc by VeriFuse's own
predictions on the test set, Q3 is a descriptive diagnostic of this model's
routing behavior. It is not used for statistical generalization, model
selection, or evidence of superiority over another method.

\paragraph{Sample-level routing response.}
Q4 uses LMVD test samples to examine two continuous relationships: how the
unimodal prediction gap varies with fallback mass, and how the audio--visual
latent-dispersion difference varies with fallback direction. For each sample,
we first average the relevant quantities across the three validation-selected
checkpoints and then form five equal-count bins along the horizontal axis of
each panel. Markers show bin means; shaded regions are descriptive
standard-error bands, computed as the bin mean $\pm 1.96\times\mathrm{SE}$
across videos after checkpoint averaging. Because videos from the same
participant need not be independent, these bands summarize video-level spread
and are not interpreted as participant-level confidence intervals or used for
hypothesis testing. This separation mirrors the model design: compatibility
controls the consensus--fallback balance, whereas modality-specific
concentration and dispersion determine the relative weights within fallback.

\section{Efficiency Analysis}
\label{app:efficiency}

We compare VeriFuse with representative task-specific baselines using one
pre-extracted feature sequence with batch size 1 and $T=256$ valid time steps.
The counting boundary is the complete trainable downstream model from input
features to final logits. For VeriFuse, this includes both modality-specific
Temporal Evidence Encoders, attentive statistics pooling, Gaussian evidence
heads and unimodal classifiers, compatibility verification, adaptive routing
and fusion, and the final classifier. Upstream feature extraction (OpenSMILE, VGGish, facial landmark detectors) is excluded from comparison, as all methods start from the same pre-extracted features provided by the dataset.

Trainable parameter counts are obtained from the instantiated models. FLOPs
are estimated by operator-level MAC accounting, including linear,
convolutional, and attention matrix products, with
$\mathrm{FLOPs}=2\times\mathrm{MACs}$. For CAF-Mamba and DepMamba, the
estimate additionally includes the selective-scan recurrence derived from
their released SSM configurations; these entries are marked with $\dagger$.

\begin{center}
\small
\setlength{\tabcolsep}{4pt}
\renewcommand{\arraystretch}{1.08}
\begin{tabular}{@{}llrr@{}}
\toprule
Dataset & Method & \shortstack{Trainable\\params (M)} & FLOPs (G) \\
\midrule
\multirow{4}{*}{D-Vlog}
& \textbf{VeriFuse (ours)} & \textbf{0.527} & \textbf{0.202} \\
& DEP-Former & 8.431 & 3.187 \\
& CAF-Mamba & 4.021 & 2.130$^\dagger$ \\
& DepMamba & 7.714 & 3.560$^\dagger$ \\
\midrule
\multirow{4}{*}{LMVD}
& \textbf{VeriFuse (ours)} & \textbf{0.247} & \textbf{0.107} \\
& DEP-Former & 8.444 & 3.194 \\
& CAF-Mamba & 4.096 & 2.190$^\dagger$ \\
& DepMamba & 7.831 & 3.680$^\dagger$ \\
\bottomrule
\end{tabular}
\captionof{table}{Complete downstream-model complexity for one pre-extracted
feature sequence with batch size 1 and $T=256$ valid steps. Lower is better;
$\dagger$ includes an analytic selective-scan term.}
\label{tab:efficiency}
\end{center}

Table~\ref{tab:efficiency} shows that VeriFuse has the smallest parameter and
FLOP counts among the representative task-specific models included in the
table. The two complete modality encoder branches account for 85.7\%/86.3\% of
VeriFuse's trainable parameters and more
than 99.9\% of its counted MACs on D-Vlog/LMVD; the remaining cost comes from
compatibility verification, adaptive fusion, and readout. Relative to
CAF-Mamba, the most compact comparison baseline, CAF-Mamba has approximately
$7.6\times$ and $16.6\times$ as many parameters as VeriFuse on D-Vlog and
LMVD, respectively, and requires about $10.5\times$ and $20.5\times$ as many
FLOPs. This reduction follows from performing verification and routing on
compact modality summaries rather than adding another heavy cross-modal
sequence-modeling stack.

\section{Hyperparameter Sensitivity Analysis}
\label{app:sensitivity}

After fixing the released configuration, we conducted a local
one-factor-at-a-time sensitivity analysis around it. The analysis covers the
minimum verification coefficient
$g_{\min}$, fusion temperature $\tau_f$, dispersion penalty $\rho$,
compatibility scale $\lambda_c$, unimodal-supervision weight $\lambda_{uni}$,
and sample-consistency weight $\lambda_{sc}$. Each three-point grid is centered
at the released value and includes one lower and one higher neighbor. We use
absolute offsets of $\pm0.05$ for $g_{\min}$ and $\lambda_{uni}$,
$\pm0.10$ for $\tau_f$ and $\rho$, and multiplicative factors
$\{0.8,1.0,1.2\}$ relative to the released values of $\lambda_c$ and
$\lambda_{sc}$. Because $\tau_f$ and $\lambda_{sc}$ are dataset-specific,
their grids are instantiated separately for D-Vlog and LMVD. This local grid
probes stability near the released configuration rather than re-optimizing the
model. For each parameter, we vary only that value while holding the data
partitions, architecture, optimization settings, and all remaining
hyperparameters fixed. Each setting is evaluated over three runs, with
checkpoints selected by validation Avg. Table~\ref{tab:sensitivity} reports the
corresponding test Avg as a post-hoc characterization of the frozen
configuration's local neighborhood. The grid is descriptive and is not used to
update the submitted configuration.

\begin{center}
\small
\setlength{\tabcolsep}{3.2pt}
\renewcommand{\arraystretch}{1.05}
\begin{tabular}{@{}llcc@{}}
\toprule
\multirow{2}{*}{Parameter} & \multirow{2}{*}{Value}
& \multicolumn{2}{c}{Test Avg (\%)} \\
\cmidrule(lr){3-4}
& & D-Vlog & LMVD \\
\midrule
\multirow{3}{*}{$g_{\min}$}
& 0.20 & 76.41$\pm$0.09 & 71.07$\pm$1.48 \\
& \textbf{0.25} & \textbf{76.85$\pm$0.71} & \textbf{74.37$\pm$1.92} \\
& 0.30 & 75.22$\pm$0.98 & 72.55$\pm$0.82 \\
\midrule
\multirow{3}{*}{$\tau_f$}
& 0.60/0.80 & 74.82$\pm$3.04 & 72.48$\pm$0.07 \\
& \textbf{0.70/0.90} & \textbf{76.85$\pm$0.71} & \textbf{74.37$\pm$1.92} \\
& 0.80/1.00 & 74.71$\pm$3.03 & 71.56$\pm$1.48 \\
\midrule
\multirow{3}{*}{$\rho$}
& 0.65 & 75.72$\pm$1.37 & 72.05$\pm$1.32 \\
& \textbf{0.75} & \textbf{76.85$\pm$0.71} & \textbf{74.37$\pm$1.92} \\
& 0.85 & 74.86$\pm$2.49 & 71.76$\pm$3.82 \\
\midrule
\multirow{3}{*}{$\lambda_c$}
& 0.80 & 76.15$\pm$0.61 & 73.34$\pm$0.95 \\
& \textbf{1.00} & \textbf{76.85$\pm$0.71} & \textbf{74.37$\pm$1.92} \\
& 1.20 & 75.09$\pm$3.23 & 73.05$\pm$2.50 \\
\midrule
\multirow{3}{*}{$\lambda_{uni}$}
& 0.25 & 76.28$\pm$1.29 & 74.43$\pm$3.00 \\
& \textbf{0.30} & \textbf{76.85$\pm$0.71} & \textbf{74.37$\pm$1.92} \\
& 0.35 & 74.80$\pm$2.94 & 71.75$\pm$2.10 \\
\midrule
\multirow{3}{*}{$\lambda_{sc}$}
& 0.040/0.024 & 76.32$\pm$0.17 & 72.05$\pm$1.99 \\
& \textbf{0.050/0.030} & \textbf{76.85$\pm$0.71} & \textbf{74.37$\pm$1.92} \\
& 0.060/0.036 & 76.77$\pm$0.58 & 73.39$\pm$1.55 \\
\bottomrule
\end{tabular}
\captionof{table}{Local one-factor-at-a-time sensitivity. Test Avg is reported
as mean $\pm$ standard deviation over three runs. A single value is shared by
both datasets; paired values are D-Vlog/LMVD. Boldface marks the released
setting.}
\label{tab:sensitivity}
\end{center}

No tested one-factor perturbation improves the mean Test Avg on both datasets.
The table is therefore intended as a local robustness check around the released
configuration rather than as a model-selection sweep.

\end{document}